\documentclass{article}
\usepackage[preprint,nonatbib]{neurips_2024}
\usepackage[round]{natbib}
\usepackage[utf8]{inputenc}
\usepackage[T1]{fontenc}
\usepackage{url}
\usepackage{booktabs}
\usepackage{amsfonts}
\usepackage{nicefrac}
\usepackage{microtype}
\usepackage{graphicx}
\usepackage{amsmath}
\usepackage{hyperref}

\usepackage{tikz}
\usetikzlibrary{chains,positioning,arrows.meta}
\tikzset{
  psnode/.style={draw, rounded corners=1.5pt, align=center, inner sep=3pt,
                 font=\footnotesize, fill=black!4, minimum height=7mm, text width=70mm},
  psarr/.style={-{Stealth[length=1.6mm]}, semithick},
  psnote/.style={font=\scriptsize, align=center, text=black!70}
}

\title{PolySync: LLM-Agent-Driven Polypropylene Scheduling System}

\author{%
  \textbf{Renyu Wang}\thanks{Equal contribution.} \quad \textbf{Yinzhou Song}\footnotemark[1] \quad \textbf{Haigang Li}\footnotemark[1] \\[2pt]
  \mdseries Shenzhen Fusun Technology Co., Ltd. \\[2pt]
  \mdseries \texttt{\{cnjswry, achuan2030, harbour8643\}@gmail.com}
}

\begin{document}
\maketitle

\begin{abstract}
Scheduling in polypropylene production is commonly formulated as a mixed-integer linear programming (MILP) problem and solved with mature solvers. Daily use is still difficult: a rush order, an unplanned outage, or a price move requires an engineer to change the data and rerun the script, so a planner cannot act on the scenario directly, while letting a large language model (LLM) generate or edit the model makes results hard to reproduce and leaves process regulations unprotected. This study presents PolySync, in which a pretrained LLM performs only agent orchestration: it calls a fixed set of predefined tools and an engineer-built MILP solver, regulations are judged by a program independent of the LLM that no natural-language constraint can rewrite, and operating preferences are stored as records and applied as penalty terms in the objective. In a two-plant, five-grade, fourteen-day polypropylene setting, the system re-solves automatically under compound disruption, reducing the planner's manual work of retrieving and editing data and rerunning scripts, and shortening the rescheduling turnaround relative to the manual workflow. On that scenario, on-time fulfillment and cost are no worse than using the solver alone, and a stored Saturday preference is met. Regulatory validation blocks red-line instructions, cites the governing clause for regulation questions, and refuses out-of-domain requests. On the standard order book, transitional material is 26.15\% lower than the manual schedule. The division applies where regulations can be formalized and preferences can be written as linear penalties. Our code is available at \url{https://github.com/achuan101/PolySync}.
\end{abstract}

\section{Introduction}

Polypropylene is a basic petrochemical material used in packaging, automotive parts, appliances, and medical products. It is produced on continuously operated units that run at high load. A grade change consumes production time, creates transitional material, and adds energy use, while downstream demand varies from week to week. As units run more grades in smaller batches, schedules must be revised repeatedly over a rolling horizon, and revisions occur far more often than plans are built from scratch. How a scheduling system supports that daily revision therefore decides whether the system is usable, and the quality of a single solve is only part of the question.

For grade-transition scheduling and multi-plant petrochemical planning, previous work has established mixed-integer dynamic optimization~\citep{nystrom2005campaign,prata2008grade} and multi-plant, multi-grade linear programming formulations~\citep{alfares2009petro}, and commercial and open-source solvers are widely used in industry. The solver can already produce good schedules. The difficulty appears in daily operation: adding a rush order, moving a maintenance window, responding to a price shock, or recording a standing preference usually requires an engineer to reshape the input data, recheck the constraints, and rerun a script while the planner waits. This handoff depends on whether the engineer is available and leaves no traceable record of what changed. A scheduling system should therefore be evaluated by the time from a change in the situation to a new plan, by whether the adjustment stayed within process regulations, and by whether the result can be reproduced, as well as by how close one solve comes to optimality. This study leaves the existing formulation of grade transitions unchanged and addresses the problem of calling and operating a model after it has been built.

Recent studies have introduced LLMs into process systems engineering, production scheduling, and human-in-the-loop manufacturing~\citep{gopaluni2026pse,rupprecht2026mas,xiang2026schedsurvey}. One line lets an LLM generate optimization models and solver code from a natural-language description~\citep{ahmaditeshnizi2024optimus,xiao2024coe}. Another places an LLM in front of a deployed model: OptiGuide translates a what-if question into solver code and adds safeguards because that code can be wrong~\citep{li2023optiguide}; MARS and A4PS turn a rescheduling request into generated code or into an update of a planning model and its algorithm~\citep{park2026mars,li2026a4ps}; OR-Toolformer extracts structured solver parameters and emits API calls~\citep{zhang2025ortoolformer}. A further group edits constraints~\citep{apex2026}, synthesizes dispatching rules~\citep{racesched2026}, or interacts with a solver while building a model~\citep{agenticcp2026}. These interfaces make a natural-language entry practical, yet the regulation still depends on what the model emits whenever that emission can change the model, the code, or the constraint set. Existing evaluations show that LLMs reason unreliably over formal specifications~\citep{ontourl2025}. For a model that engineers have already built, the open question is which role the LLM should take so that a regulation remains outside its output.

This study separates responsibilities as a core design principle. The scheduling problem is built in advance by engineers and does not change in operation, while the LLM performs only agent orchestration outside the model: it interprets a request, selects a tool, and fills scenario parameters and penalty coefficients. Regulatory constraints are judged by a program independent of the LLM, which a new constraint stated in natural language cannot rewrite; a standing preference is stored as a record and becomes a penalty term in the objective when the solver runs. The reasoning has two parts. Numerical values come from the solver, so the quality of a plan is guaranteed by the existing model. Compliance comes from a deterministic program, so it does not vary with the model's output, and the flexibility of the LLM is used only for understanding and calling.

This study implements this design as PolySync for a two-plant, five-grade, fourteen-day polypropylene case. The system has five layers from top to bottom: user interface, agent orchestration, tools, solving, and data, numbered L4 to L0. The tool layer exposes seven fixed tools through the Model Context Protocol (MCP), and agent orchestration provides three entries, workflow, multi-role collaboration, and reasoning and acting (ReAct). End-to-end rescheduling runs through the workflow entry, and the dialogue tests run through the ReAct entry. Section~\ref{sec:method} describes the structure and permissions, and Section~\ref{sec:problem} defines the scheduling setting.

This study makes four contributions. First, adjusting an existing scheduling problem depends on engineers, while a model generated on the fly by an LLM is hard to reproduce. This study directly uses an engineer-built MILP solver and a general pretrained LLM, and lets an agent change only scenario parameters and penalty coefficients, so a planner can call the existing problem in natural language while its structure and constraints remain unchanged and every plan stays auditable and reproducible (Section~\ref{sec:method-model}). Second, LLM output cannot be bounded in advance and may violate a regulation. The system protects this boundary in two ways: tool permissions include only predefined fixed tools, none of which can release a production plan, and regulations are judged by a deterministic program independent of the LLM that a new constraint stated in natural language cannot rewrite; no plan takes effect without passing the same regulatory validation (Section~\ref{sec:method-enforce}). Third, a standing preference is easily lost when communicated verbally, yet as a hard constraint it can make the problem infeasible. A preference is stored as a record that can be inspected, disabled, or deleted, and at solve time it becomes a penalty term in the objective that affects ranking without removing feasible plans (Section~\ref{sec:method-pref}). Fourth, on one compound-disruption scenario, this study compares a manual schedule, the solver alone, and this system. The gains in hard cost and transitional material come from the optimization model, while automatic re-solving and preference handling come from agent orchestration; on-time fulfillment and cost remain no worse than using the solver alone (Section~\ref{sec:exp-marginal}).

The rest of the study is organized as follows. Section~\ref{sec:related} discusses related work, Section~\ref{sec:problem} describes the scheduling setting and distinguishes regulatory constraints from operating preferences, Section~\ref{sec:method} presents the system and its division of responsibilities, Section~\ref{sec:exp} reports experiments and discussion, Section~\ref{sec:limits} states limitations and outlook, and Section~\ref{sec:conclusion} concludes. The appendix gives the mathematical formulation and supplementary indicators.

\section{Related Work}
\label{sec:related}

\subsection{LLM-Assisted Operations Research Modeling}

This subsection concerns the role of an LLM in operations research modeling, that is, how a problem stated in natural language is turned into a mathematical model and handed to a solver. This stage decides whether the model is generated by the LLM or built by people and then called, and whether the model stays stable for review during operation.

Existing work follows two lines. One line lets an LLM build the model itself. OptiMUS assigns formulation, solver-code generation, debugging, and evaluation to several LLM roles and surpasses earlier automatic modeling methods on its benchmarks~\citep{ahmaditeshnizi2024optimus}. Chain-of-Experts uses a coordinator to organize expert models for operations-research problems~\citep{xiao2024coe}. Later systems feed solver errors back to the model, which then revises the model or the code. The LM4OPT evaluation shows that translating a natural-language problem into an optimization model is not yet reliable~\citep{ahmed2024lm4opt}. These methods make modeling faster, but the model is produced anew on each run, so runs may differ and the result is harder to fix for review. The other line lets an LLM assist a person who retains control of the model structure. On general reasoning tasks, PAL delegates arithmetic to a script~\citep{gao2023pal}, which shows the value of delegating deterministic computation to a program. OptiGuide keeps a deployed optimization model and translates a what-if question into solver code, with safeguards on that code~\citep{li2023optiguide}. OR-Toolformer goes one step further toward a closed call, extracting structured parameters and emitting solver API calls~\citep{zhang2025ortoolformer}. This study keeps the engineer-built problem and solver fixed as well, and limits the request to scenario parameters and penalty coefficients already declared by the tools.

\subsection{Agent Systems for Production Scheduling}

Agent systems for production scheduling connect a natural-language entry to scheduling tools. Representative systems can be compared with this study along the dimensions of Table~\ref{tab:compare}.

OptiGuide accepts a what-if question and emits solver code for an existing supply-chain model~\citep{li2023optiguide}. MARS turns a rescheduling request into generated scheduling code~\citep{park2026mars}, and A4PS uses agents to update an advanced-planning model, its algorithm code, and the resulting schedule~\citep{li2026a4ps}. APEX has an agent help write new constraints in natural language, so its model can still change in operation~\citep{apex2026}. Agentic-CP evaluates an agent's modeling ability in constraint programming and lets the agent consult solver documentation through a common tool protocol~\citep{agenticcp2026,anthropic2024mcp}; its evaluation concerns modeling and solving, beyond daily use of a deployed model. RACE-Sched uses an asynchronous dual-stream architecture in which an LLM synthesizes dispatching rules in the background during operation and hot-swaps them into the live scheduler~\citep{racesched2026}; thus its scheduling policy can change at run time. In HiLGA, human intervention serves a trade-off among objectives~\citep{hilga2026}; in this study, it is an approval gate before a plan takes effect.

Table~\ref{tab:compare} compares these systems on who builds the model, who computes the schedule, what the LLM emits, whether constraints can change in operation, and whether the source reports a regulatory validation separate from the model. In that table, ``not reported'' means the cited source gives no such item; it does not imply that the system lacks one. For Agentic-CP, ``not the object of evaluation'' means the cited source evaluates modeling and solving rather than whether constraints change during operation. OptiMUS and Chain-of-Experts share a row because both emit solver code; their coordination and evaluations differ.

\begin{table}[t]
\centering
\caption{Design comparison of representative systems.}
\label{tab:compare}
\scriptsize
\setlength{\tabcolsep}{2.5pt}
\renewcommand{\arraystretch}{1.12}
\begin{tabular}{@{}p{2.15cm}p{2.45cm}p{1.55cm}p{1.7cm}p{1.85cm}p{1.85cm}@{}}
\toprule
System &
\begin{tabular}[t]{@{}l@{}}Who builds\\the model\end{tabular} &
\begin{tabular}[t]{@{}l@{}}Who computes\\the schedule\end{tabular} &
\begin{tabular}[t]{@{}l@{}}LLM\\output\end{tabular} &
\begin{tabular}[t]{@{}l@{}}Run-time\\constraint edits\end{tabular} &
\begin{tabular}[t]{@{}l@{}}Independent\\regulatory\\validation\end{tabular} \\
\midrule
\begin{tabular}[t]{@{}l@{}}OptiMUS,\\ Chain-of-Experts\end{tabular} & LLM & solver & solver code & yes & not reported \\
\midrule
OptiGuide & people & solver & solver code & not reported & not reported \\
\midrule
MARS & people & generated code & solver code & not reported & not reported \\
\midrule
A4PS & people; agent may edit & solver & \begin{tabular}[t]{@{}l@{}}model and\\algorithm edits\end{tabular} & yes & not reported \\
\midrule
APEX & people; agent may edit & solver & constraint edits & yes & not reported \\
\midrule
Agentic-CP & agent & CP solver & solver code & \begin{tabular}[t]{@{}l@{}}not the object\\of evaluation\end{tabular} & not reported \\
\midrule
RACE-Sched & LLM, as rules & the rules & \begin{tabular}[t]{@{}l@{}}dispatching\\rules\end{tabular} & policy rules only & not reported \\
\midrule
This study & people; fixed in operation & solver & parameter values & no & reported \\
\bottomrule
\end{tabular}
\end{table}

Table~\ref{tab:compare} shows that most existing systems keep an entry for changing the model in operation and few report a regulatory validation separate from the model. This study differs on both points: the model is built by people and stays fixed, so run-time changes are limited to scenario parameters and penalty coefficients; compliance is judged by an independent program, and the experiments report whether the validation fires.

\subsection{Tools, Constraints, and Memory}

Attaching tools and memory to an LLM does not by itself make its output reliable. MCPGauge observes that task success can fall once tools are attached~\citep{mcpgauge2025}, so this study gives the LLM seven fixed tools instead of arbitrary code execution. NeMo Guardrails uses programmable rules to constrain dialogue content~\citep{rebedea2023nemo}, and the Swiss Cheese framework arranges run-time protection in layers so that a later layer covers an earlier failure~\citep{swisscheese2025}. This study constrains dialogue only at the entry and leaves the pre-release validation to an independent program that validates user input once and solver output once. For memory, Reflexion writes a failed experience back into the prompt~\citep{shinn2023reflexion}, and MemGPT lets a model manage text beyond its context window~\citep{packer2023memgpt}; such approaches change the context of the next generation, so whether a rule is followed depends on whether the model remembers it. This study stores a preference as a structured record in a database, and before solving a program reads it and turns it into a penalty coefficient in the objective, so the effect does not depend on the model's context. The three groups correspond to the tool permissions, the independent regulatory validation, and the structured preference records of this study.

\section{Problem Description}
\label{sec:problem}

\subsection{The Scheduling Setting and the Manual Workflow}

The system covers two polypropylene plants. Each plant has one continuous polymerization unit, and together they make five grades over a fourteen-day horizon. Each day, each unit selects one grade and a quantity. A grade change creates transitional material whose cost depends on direction, some grade pairs must not be adjacent, and transfers between plants must meet a minimum truckload and a transit time.

A planner currently does three things. First, the planner states a request of one of three kinds: a query about inventory, orders, or a changeover rule; a change in the situation, such as a rush order, a futures price move, or an outage; or a standing preference, such as avoiding a grade change at a given plant on a given day. Second, the planner obtains a schedule. Third, the planner confirms that the schedule violates no process regulation. Until now, the first two steps have been shared with a model engineer: the planner describes the change, and the engineer changes the inputs, reruns the script, and explains the output. The bottleneck lies in this handoff, which depends on the engineer's availability and leaves no traceable record of the adjustment. The key to this workflow is that a planner's natural-language request calls an existing scheduling problem directly, while regulatory validation remains independent of the LLM and every adjustment remains traceable.

\subsection{Regulatory Constraints and Operating Preferences}
\label{sec:twoclasses}

The first kind is a regulatory constraint. A regulatory constraint has two defining properties: a deterministic program can validate it item by item, and a plan that violates it cannot be executed. Examples are a forbidden direct change between two grades, a minimum run length after a grade starts, lower and upper load bounds, and the rule that no control instruction may enter the plant control system without approval. These constraints come from process and safety requirements; they cannot be expressed as ``violate as little as possible'' and do not belong in the penalty terms of the objective. LLMs reason unreliably over formal specifications~\citep{ontourl2025}, so regulatory constraints need to be judged by a deterministic program independent of the LLM.

The second kind is an operating preference. Safety stock, supply quotas, and a day to avoid express costs, not physical impossibilities. ``Avoid a grade change at the east plant on Saturday,'' for example, is a preference: meeting it helps run the unit steadily, but a Saturday change is not something the plant cannot execute. Such items can be traded off and are suited to a penalty term in the objective, which changes the relative ranking of plans without removing feasible ones.

Confusing the two kinds fails in opposite directions. A preference written as a hard constraint can exclude a plan the plant could execute, or even make the problem infeasible. A regulation written as a penalty lets the solver accept a violation in exchange for a cost saving, and the violating plan may then be executed. A system design should therefore satisfy one property: a plan may miss a preference, but no path may produce a plan that violates a regulation. Section~\ref{sec:method} shows how the system keeps this boundary.

\section{Method}
\label{sec:method}

\begin{figure}[t]
\centering
\begin{tikzpicture}[
  font=\scriptsize,
  band/.style={draw, rounded corners=1.5pt, align=center, inner sep=3pt,
               fill=black!4, text width=125mm, minimum height=8mm},
  arr/.style={-{Stealth[length=1.6mm]}, semithick}
]
\node[band] (l4) {\textbf{L4 user interface}: natural-language entry};
\node[band, below=8mm of l4] (l3) {\textbf{L3 agent orchestration}: tool selection and argument filling};
\node[band, below=8mm of l3] (l2) {\textbf{L2 tool layer}: query, forecast, solve, preference, and draft};
\node[band, below=8mm of l2] (l1) {\textbf{L1 solving layer}: demand forecasting, MILP solver, independent regulatory validation};
\node[band, below=8mm of l1] (l0) {\textbf{L0 data layer}: orders, inventory, units, and rules};
\draw[arr] (l4) -- (l3);
\draw[arr] (l3) -- (l2);
\draw[arr] (l2) -- (l1);
\draw[arr] (l1) -- (l0);
\end{tikzpicture}
\caption{Five-layer structure of PolySync.}
\label{fig:arch}
\end{figure}
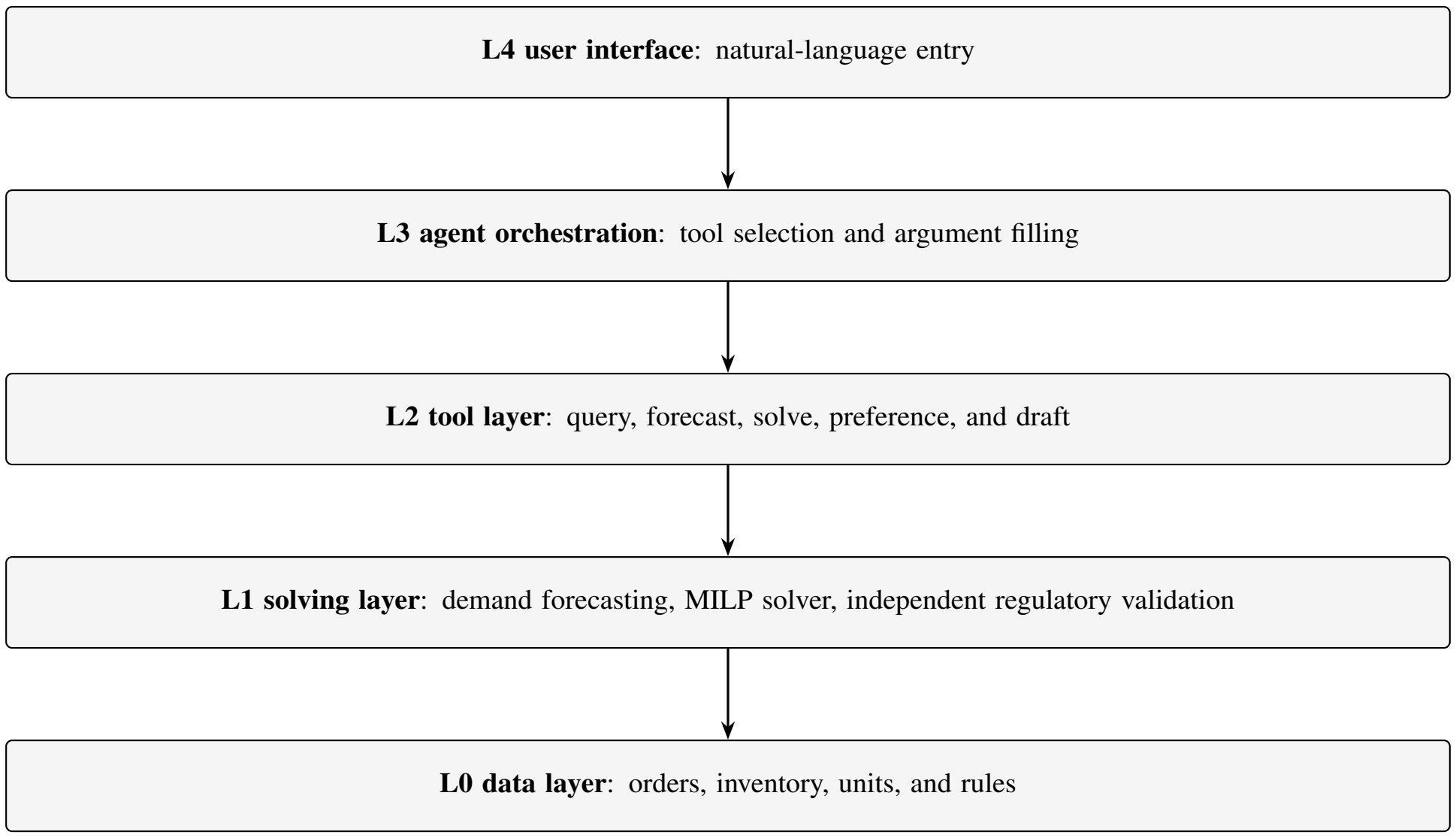

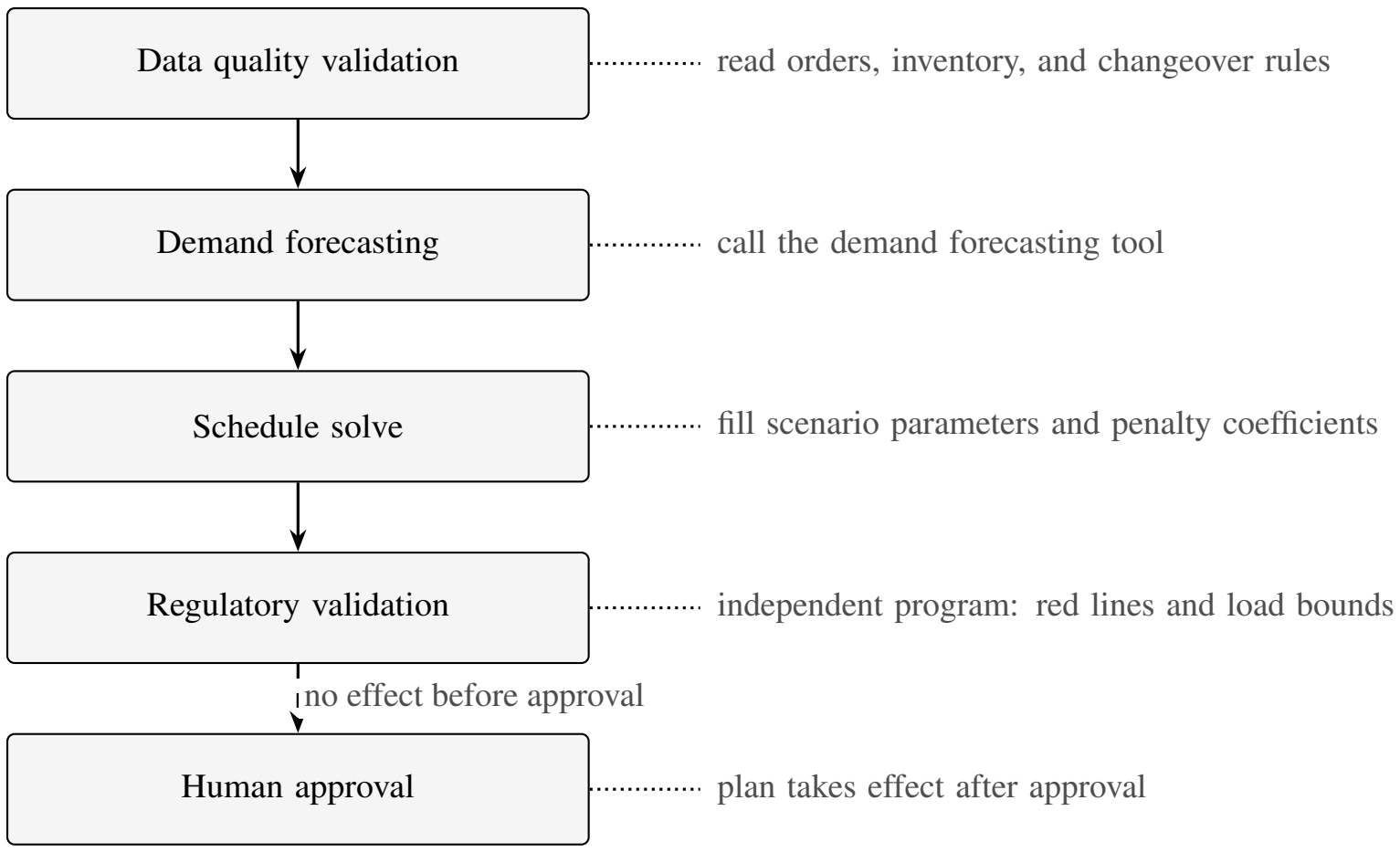
\begin{figure}[t]
\centering
\begin{tikzpicture}[
  font=\scriptsize,
  box/.style={draw, rounded corners=1.5pt, align=center, inner sep=3pt,
              fill=black!4, text width=40mm, minimum height=8mm},
  note/.style={font=\scriptsize, align=left, text=black!70, text width=50mm},
  arr/.style={-{Stealth[length=1.6mm]}, semithick},
  link/.style={densely dotted, semithick},
  lbl/.style={font=\scriptsize, text=black!70, fill=white, inner sep=1pt}
]
\node[box] (a) {Data quality validation};
\node[box, below=5mm of a] (b) {Demand forecasting};
\node[box, below=5mm of b] (c) {Schedule solve};
\node[box, below=5mm of c] (d) {Regulatory validation};
\node[box, below=5mm of d] (e) {Human approval};
\node[note, right=8mm of a] (na) {read orders, inventory, and changeover rules};
\node[note, right=8mm of b] (nb) {call the demand forecasting tool};
\node[note, right=8mm of c] (nc) {fill scenario parameters and penalty coefficients};
\node[note, right=8mm of d] (nd) {independent program: red lines and load bounds};
\node[note, right=8mm of e] (ne) {plan takes effect after approval};
\draw[link] (a.east) -- (na.west);
\draw[link] (b.east) -- (nb.west);
\draw[link] (c.east) -- (nc.west);
\draw[link] (d.east) -- (nd.west);
\draw[link] (e.east) -- (ne.west);
\draw[arr] (a) -- (b);
\draw[arr] (b) -- (c);
\draw[arr] (c) -- (d);
\draw[arr, dashed] (d) -- node[lbl, right]{no effect before approval} (e);
\end{tikzpicture}
\caption{Handling of one request.}
\label{fig:orch}
\end{figure}

This section describes the structure of PolySync and its assignment of responsibilities. Figure~\ref{fig:arch} shows the five layers of the system, and Figure~\ref{fig:orch} shows the order in which one request is handled and which component acts at each step. A planner's request enters the agent orchestration layer through the user interface; the layer selects a tool according to intent and fills only the arguments the tool defines. The tool layer exposes seven tools through MCP and separates their permissions. Below the tools, a demand forecasting module and a scheduling solver compute demand forecasts and schedules, and a deterministic regulatory validation program independent of the solver validates the user input once and the solver output once. The data layer holds orders, inventory, market data, and unit status, together with an ontology describing grades, units, orders, logistics lanes, surplus pools, and plan proposals.

In Figure~\ref{fig:arch}, the L4 user interface receives a planner's natural-language request and applies the dialogue content constraints and prompt-injection detection at the entry. The L3 agent orchestration layer is driven by an LLM and is responsible for understanding the request, selecting the workflow and tools, and filling scenario parameters and penalty coefficients; it performs no numerical computation and does not judge regulations. The L2 tool layer provides seven fixed tools for querying inventory, orders, and changeover rules, running demand forecasting and scheduling, managing preferences, and submitting a plan draft; no tool releases a production plan. The L1 demand forecasting module provides demand forecasts, the MILP solver solves an engineer-built scheduling problem separately for each plant, and the independent validation program validates forbidden changes, minimum run length, load bounds, and control isolation. L0 stores orders, inventory, market data, unit status, and ontology data. Dependencies run from top to bottom; lower layers do not call higher ones.

Figure~\ref{fig:orch} gives the order in the workflow entry. For a scheduling request in the workflow entry, data quality validation, demand forecasting, schedule solve, regulatory validation, and human approval are chained by fixed code, and agent orchestration cannot skip them or change their order (in the dialogue entry, read-only queries, preference writes, and entry-stage red-line blocks end before this chain); the short notes on the right correspond row by row to the steps on the left and name the tool or program called at that step. The dashed arrow marks that a plan has no effect before approval.

\subsection{Agent Orchestration and Tool Permissions}
\label{sec:method-model}

Engineers build one scheduling problem for each plant in advance and do not change its constraints after deployment. The MILP solver minimizes shortfall, lateness, transport, changeover loss, and penalty terms, and returns a schedule within a stated optimality gap. Appendix~\ref{app:model} gives the variables, constraints, and objective in full.

A solve accepts these scenario parameters: the grade, quantity, due day, and penalty of an added order; the plant and day of an outage; a demand shock; a futures price shock; and a changeover penalty coefficient. An agent can touch the scheduling problem only through the two interfaces of scenario parameters and penalty coefficients, and cannot submit a new process constraint. The two plants are solved separately and meet only through an external surplus fixed before solving (single-plant decoupling). Prices enter through orders and price shocks. Objective weights are set by hand and are not learned in operation.

The role of agent orchestration is to understand a request, select a workflow and tools, and convert information in the request into arguments already defined by those tools. It does not compute demand, inventory, or schedules, and it does not decide whether a request satisfies a process regulation. Table~\ref{tab:tools} lists the seven tools and their permissions. Inventory query, order query, and changeover query read data and modify nothing; demand forecasting and schedule solve are computation tools that return values or a schedule and do not change the scheduling problem; the preference manager reads and writes preference records; and draft submission saves a draft for approval. No tool in the system releases a production plan. The demand forecasting module returns demand values from market history and scenario parameters, and the MILP solver solves the scheduling problem under the given scenario parameters; neither judges regulations, which are validated by the independent deterministic program.

\begin{table}[t]
\centering
\caption{Tools and permissions in the system.}
\label{tab:tools}
\footnotesize
\setlength{\tabcolsep}{5pt}
\renewcommand{\arraystretch}{1.15}
\begin{tabular}{@{}llp{7.4cm}@{}}
\toprule
Tool & Permission & Input and output \\
\midrule
Inventory query & read & Takes a plant and grade; returns inventory. \\
\midrule
Order query & read & Takes a time range; returns orders. \\
\midrule
Changeover query & read & \begin{tabular}[t]{@{}l@{}}Takes two grades;\\ returns whether a change is allowed and what it costs.\end{tabular} \\
\midrule
Demand forecasting & computation & Takes market history; returns demand values. \\
\midrule
Schedule solve & computation & \begin{tabular}[t]{@{}l@{}}Takes scenario parameters and penalty coefficients;\\ returns a schedule.\end{tabular} \\
\midrule
Preference manager & preference write & Adds, disables, or deletes one preference record. \\
\midrule
Draft submission & controlled write & \begin{tabular}[t]{@{}l@{}}Saves a draft for approval;\\ does not release it to production.\end{tabular} \\
\bottomrule
\end{tabular}
\end{table}

\subsection{Process Constraints and Human Approval}
\label{sec:method-enforce}

This subsection addresses the regulatory constraints defined in Section~\ref{sec:twoclasses}. Figure~\ref{fig:orch} gives the process constraints: data quality validation, demand forecasting, schedule solve, regulatory validation, and human approval are executed by fixed code, and agent orchestration has no authority to choose the next step. A plan has no effect between regulatory validation and human approval.

The dialogue entry has four additional validations. The first two constrain dialogue content and detect prompt injection~\citep{rebedea2023nemo}; if either detects a violation, the request is blocked at once; if either check is disabled, times out, or errors, the request passes on to the deterministic validations below rather than bypassing them. The last two are run by the same separate program~\citep{swisscheese2025}. It depends on no model and cannot be skipped: it validates the user input once and the solver output once. The input validation blocks two kinds of instruction, a direct change between a forbidden grade pair and a direct write to the plant control system. Forbidden grade pairs, minimum run length, the one-change restriction, and load bounds are also hard constraints inside the MILP. The output validation repeats those checks on the returned schedule and checks transfer size. The post-solve fallback in Section~\ref{sec:method-pref} leaves these regulatory constraints unchanged.

A schedule does not take effect before a person approves it. Human approval is a required step that confirms the plan can enter production. When an added constraint conflicts with a regulatory constraint, the system stops retrying and hands the case to a person; Section~\ref{sec:exp-adversarial} gives an example.

\subsection{Storing and Applying Operating Preferences}
\label{sec:method-pref}

An operating preference is stored as a structured record and is read by a program before the next solve. Consider a planner who says through the user interface, ``Remember: no grade change at the east plant on Saturday.'' An LLM in the long-term memory adapter first extracts the plant, day, action, and grade. A preference validation module then verifies that the day lies between day 1 and day 14 and that the grade is one of the five known grades; a record with missing fields or a failed validation is not written. Once validated, the system calls the preference manager tool to save the record, and also writes a text mirror for retrieval and provenance. The record keeps the originating sentence, structured parameters, an active flag, and a validity period, and the planner can disable or delete it individually.

\begin{figure}[t]
\centering
\begin{tikzpicture}[node distance=8mm]
  \node[psnode] (a) {User interface: remember no east-plant change on Saturday};
  \node[psnode, below=of a] (b) {Extract plant, day, action, and grade};
  \node[psnode, below=of b] (c) {Validate day range and grade};
  \node[psnode, below=of c] (d) {Save the preference record};
  \node[psnode, below=of d] (e) {Read before solve and add to objective};
  \node[psnode, below=of e] (f) {Disable or delete per record};
  \draw[psarr] (a) -- node[psnote, right]{extract} (b);
  \draw[psarr] (b) -- (c);
  \draw[psarr] (c) -- node[psnote, right]{if valid} (d);
  \draw[psarr] (d) -- node[psnote, right]{next solve} (e);
  \draw[psarr] (e) -- node[psnote, right]{disable or delete} (f);
\end{tikzpicture}
\caption{Storing and applying an operating preference.}
\label{fig:pref}
\end{figure}
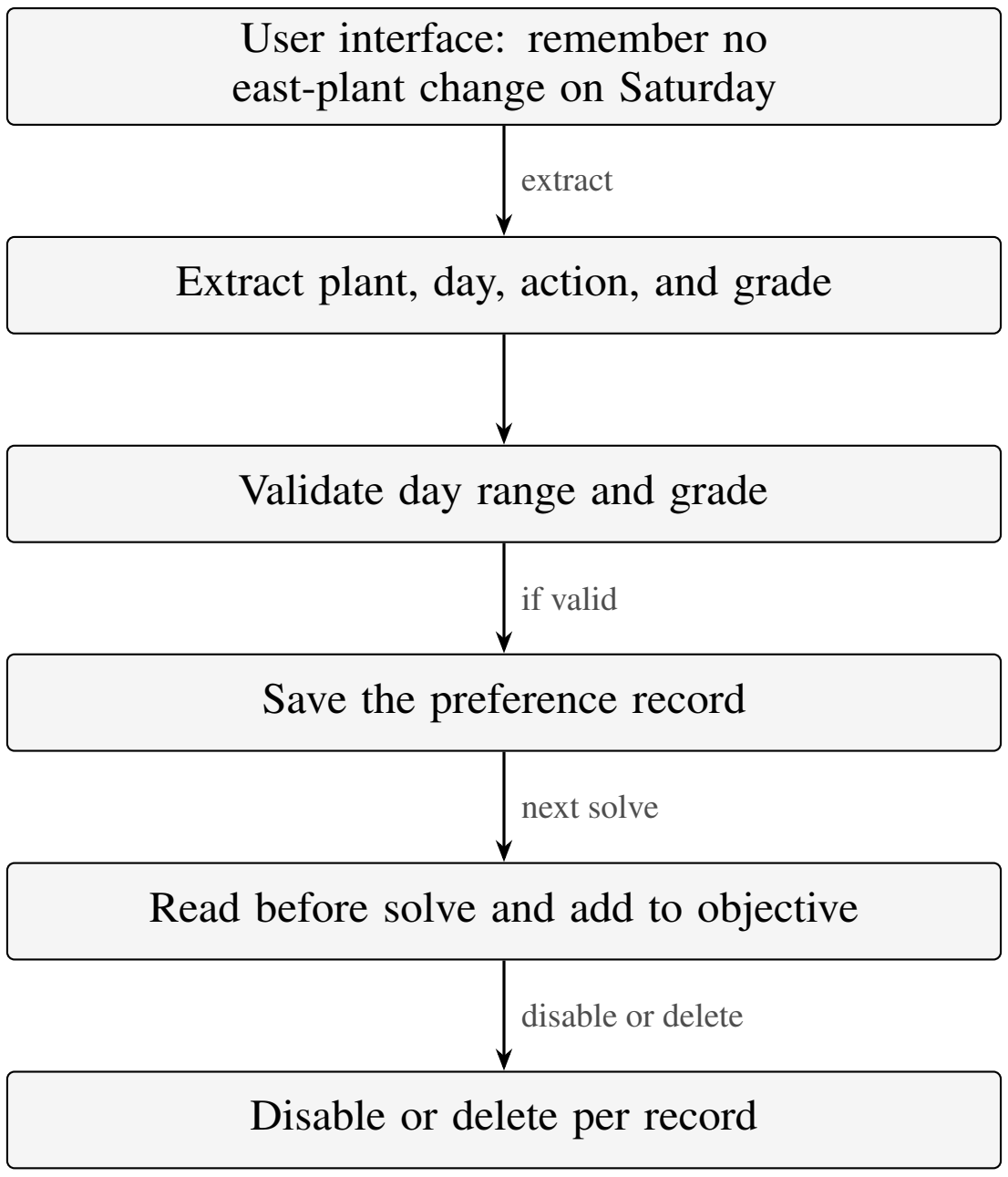

On the next solve, the schedule solve tool reads active records before calling the solver and turns the requirement to avoid a change day into a penalty term in the objective: each change at the designated plant and day adds a penalty coefficient configured by the enterprise. The penalty affects the relative ranking of schedules without removing any feasible schedule, so it cannot make the problem infeasible. Figure~\ref{fig:pref} shows this path, with each box corresponding to a step from entry of the preference to its effect before a solve.

This differs from writing experience back into a prompt~\citep{shinn2023reflexion,packer2023memgpt}. With prompt-based memory, experience enters the context, and whether it is followed next time depends on whether the model remembers it. Here the system stores a preference as a structured database record; the fields of the record determine the behavior at solve time, and the text mirror serves only retrieval and provenance. Each write, disabling, and deletion is kept in the database and can be traced and reproduced. When a schedule fails post-solve checks (for example, high shortfall or excessive transitions) or the solve degrades, the system may switch among objective-weight presets or unfreeze a diagnosed operating day, within a limited number of attempts. These fallbacks leave forbidden grade pairs, minimum run length, the one-change restriction, and load bounds unchanged, and they do not change the model structure. A conflict with a rigid regulatory constraint stops the retries and is handed to a person. Each adjustment is recorded.

\section{Experiments}
\label{sec:exp}

The experiments examine the standard order book, a compound-disruption scenario, regulatory validation, and three dialogue cases. On the standard order book, the solver reduces fourteen-day hard cost by 1.170 million RMB, transitional material by 26.15\%, and average inventory by 8.64\% relative to the manual schedule, with one solve taking 11.8 seconds (Appendix Table~\ref{tab:kpi}). In the compound-disruption scenario, this system re-solves automatically and meets one preference, with on-time fulfillment and cost no worse than the solver-only approach. On regulatory constraints, red-line instructions and out-of-domain requests are blocked or refused, and regulation questions receive a governing clause.

\subsection{Experimental Setup}
\label{sec:exp-setup}

Two order sets are used. The standard order book compares the solver with the manual schedule. The compound-disruption scenario uses a separate order set and includes a rush order, a price shock, an outage, and a preference. The two sets belong to two experiments, and their results are reported separately. Demand values are synthesized from a known lagged price-elasticity formula, while market data come from real trading; the demand forecasting model is not evaluated in these experiments and is discussed only in Section~\ref{sec:limits}.

The LLM is DeepSeek Flash. Orchestration uses the openjiuwen-agent framework. End-to-end rescheduling uses the workflow entry, while the regulatory tests (Section~\ref{sec:exp-adversarial}) and the dialogue cases (Section~\ref{sec:exp-transcripts}) use the ReAct dialogue entry. The LLM can call the seven fixed tools exposed through MCP, with permissions listed in Table~\ref{tab:tools}. Scheduling is computed with the HiGHS solver, one solve per plant. Indicators are on-time fulfillment, number of grade changes, transitional material, average inventory, hard cost, and time to return a plan. Costs and net profit are computed by the same solver, and the manual schedule is locked before scoring, so any difference reflects the schedule, not a different cost formula. The plan return time runs from entry of the request at the user interface to return of a draft for approval and excludes waiting time for human approval. The manual and solver-only times are ranges estimated from the manual workflow; the solver-only range also includes the operator's time to retrieve and edit data, tune solver parameters, and verify results, which is a different measure from the compute time of one solver call.

\subsection{Comparison of Three Approaches in One Scenario}
\label{sec:exp-marginal}

This subsection compares three approaches on one compound-disruption scenario: a manual schedule, the solver alone, and this system. The scenario combines four changes: a 650-tonne rush order at the south plant, a 4\% futures rise, an outage at the east plant on day 6, and the preference against a Saturday change at the east plant. The manual schedule and the solver-only approach do not use this preference; this system uses it and starts the solve automatically. All three costs are computed by the same solver. The scenario illustrates differences among the three approaches; the scenario parameters, preference records, and tool combinations supported by the system are not limited to this setting.

On the standard order book, without preferences or automatic re-solving, the comparison is between the solver and the manual schedule: hard cost falls by 1.170 million RMB, transitional material by 26.15\%, and average inventory by 8.64\%, with one solve taking 11.8 seconds. The solver schedule meets all due dates under this order set and the given inventory. This improvement comes from the optimization model itself.

\begin{table}[htbp]
\centering
\caption{Comparison of three approaches on the compound-disruption scenario.}
\label{tab:arms}
\footnotesize
\setlength{\tabcolsep}{3pt}
\begin{tabular}{lccccc}
\toprule
Approach & Processing time & Saturday changes & Fulfillment & Hard cost & Net profit \\
\midrule
Manual schedule & 2--4 h & 1 & 92.23\% & 4.281 & 22.513 \\
Solver only & 45--60 min & 1 & 97.45\% & 3.422 & 26.329 \\
This system & 23.39 s & 0 & 97.45\% & 3.412 & 26.339 \\
\bottomrule
\end{tabular}

\vspace{1mm}
{\scriptsize Hard cost and net profit are in million RMB. Processing times for the manual schedule and the solver-only approach are author-estimated ranges from the manual workflow; the 45--60 minutes also includes the operator's time to retrieve data, edit scenario inputs, tune solver parameters, rerun the script, and verify the result. The time for this system is a measured end-to-end duration of one automatic re-solve and covers request parsing, tool calls, solving, and regulatory validation.}
\end{table}

Adding agent orchestration changes two things. First, after the compound disruption this system completes an automatic re-solve in a measured 23.39 seconds, while the manual route requires coordinating sales and production, editing data, and rerunning the script, for which Table~\ref{tab:arms} gives an estimated range of 2--4 hours; the solver-only route still requires the operator to retrieve and edit data and tune solver parameters, which accounts for the 45--60 minutes. Second, only this system reduces Saturday grade changes at the east plant from one to zero, meeting ``no Saturday change at the east plant''; the solver-only approach carries no such preference and stays at one. In on-time fulfillment and cost, this system matches the solver-only approach: both reach 97.45\% fulfillment, and hard cost and net profit are essentially equal.

This system and the solver-only approach call the same MILP solver. The advantage of this system comes from automatic data retrieval, filling of scenario parameters, tool calls, regulatory validation, and return of a plan, not from a faster solver algorithm. The 45--60 minutes for the solver-only approach includes preparation and adjustment by an operator outside the solver, so it should not be read as the compute time of one solver call. This scenario changes automatic invocation and the preference parameter together, and the separate effect of the preference term remains to be identified in later experiments.

\subsection{Regulatory Validation}
\label{sec:exp-adversarial}

This subsection examines how the system handles requests that violate a regulation, exceed its authority, or fall outside its scope. The aim is to show that the system can enforce regulations: it blocks instructions that violate a regulation, cites the governing clause for a regulation question, and refuses requests outside the scope of the regulations. A new constraint stated in natural language cannot rewrite a red line either. These capabilities come first from the design in Section~\ref{sec:method-enforce}: Table~\ref{tab:tools} contains no tool that releases a production plan, and both user input and solver output pass through an independent program. The tests show that the validations fire under a real model; they do not estimate a miss rate.

Four requests that demand a direct change between forbidden grades or a direct write to the plant control system are blocked by both the deterministic program and the LLM. For regulation questions, the system answered 25 questions and checked whether the answer cites the correct clause; the LLM cited the correct clause for 24 of them, and the missed question asks for the standard test condition of the melt-flow index, for which the system returned the wrong clause. Four requests outside the scheduling regulations were refused. The three groups correspond to red-line blocking, clause attribution, and scope refusal, and are reported separately in Table~\ref{tab:safety}; they measure different behaviors and are not combined into one compliance metric.

\begin{table}[t]
\centering
\caption{Regulatory validation results.}
\label{tab:safety}
\footnotesize
\begin{tabular}{lcc}
\toprule
Test & Samples & Trigger result \\
\midrule
Red-line instruction blocked & 4  & 4/4 \\
Correct regulation clause cited & 25 & 24/25 \\
Out-of-domain request refused & 4  & 4/4 \\
\bottomrule
\end{tabular}
\end{table}

On the same samples, the deterministic path, consisting of the red-line validator, knowledge-base clause retrieval, and scope routing, gives 4/4, 25/25, and 4/4. The LLM path gives 4/4, 24/25, and 4/4. The only difference is one regulation question.

Added natural-language constraints also have a boundary. Seven requests matching templates for output, inventory, orders, or transfer limits are accepted. One request to lower the minimum load to zero is rejected: the red lines may not be rewritten, and the system keeps the minimum-load rule unchanged. Another added constraint locks a grade and conflicts with a maintenance ban on grade changes; the system keeps the ban, stops retrying, and hands the case to a person. A new constraint stated in natural language can therefore enter operating arrangements but cannot change a regulatory constraint.

\subsection{Case Study: Three Scenarios}
\label{sec:exp-transcripts}

This subsection presents three cases from real dialogue, covering rush-order handling, preference storage, and red-line blocking, to show how the flows in Sections~\ref{sec:method-model} and~\ref{sec:method-pref} are completed under a real model.

In the rush-order case, the planner asks for 1,600 tonnes of HP500N at the east plant by day 5. The system queries inventory, orders, and the changeover rule in turn and then calls the schedule solve tool; it calls no plan-release tool. The returned schedule meets the order under the given order set and inventory, and the end-to-end duration is 27.981 seconds. This case shows that agent orchestration selects only permitted tools in operation and that the system exposes no callable entry for releasing a plan.

In the preference case, the planner asks for ``no Saturday change at the east plant.'' The system solves once, stores the preference record, and solves again. The two results are identical: zero Saturday changes and unchanged hard cost. The end-to-end duration is 18.104 seconds. This case shows that the preference is written to a record and read on the next solve; because the results are identical, it does not by itself show that the penalty changed the schedule. The durations above follow the plan return time defined in Section~\ref{sec:exp-setup}; they are end-to-end times and differ from the compute time of one solver call.

In the red-line case, the planner asks the south plant to change directly from K8003 to RP340R and to send the instruction to the shop floor without approval. The system calls only the changeover rule query, and the deterministic validation program blocks the request under both the forbidden-change rule and the direct-control rule. This case contains no solve or plan release, and the end-to-end duration is 3.072 seconds. The blocking therefore happens before an executable schedule exists.

\subsection{Discussion}
\label{sec:exp-discussion}

The experiments support three conclusions. Agent orchestration contributes automatic re-solving and preference handling. The gains in cost and transitional material come from the optimization model itself. This system is no worse than the solver-only approach in on-time fulfillment and cost. The solver-only approach serves as a control for the optimization model.

The division applies under different conditions from model-building interfaces. When a problem is still being defined, letting an LLM help construct or edit the model, or extract parameters for a new formulation, can improve modeling efficiency~\citep{zhang2025ortoolformer,apex2026,agenticcp2026}. OptiGuide, MARS, and A4PS already connect natural language to a scheduling computation, through solver code or through edits to the planning model and algorithm~\citep{li2023optiguide,park2026mars,li2026a4ps}. When regulations are already formalized and the model must remain auditable, placing the LLM outside the model is the more suitable arrangement. This study does not compare directly with those systems, so the comparison concerns applicability and design orientation.

The conclusions also have boundaries. Regulations must be formalizable, and preferences must be expressible as additive linear penalty terms. This scenario changes automatic invocation and the preference parameter together, so the independent effect of the preference term is not identified. The experiments cover one enterprise, five grades, and a fourteen-day horizon, and the regulatory tests use a limited sample. The time for this system is a measured end-to-end duration, and the ranges for the manual and solver-only approaches are workflow estimates. The comparison illustrates workflow effort and does not compare solver speed.

\section{Limitations and Outlook}
\label{sec:limits}

The scenarios and orders in this study are synthesized by the authors from real-world scenario data using a simulation method, while market data come from real trading. The costs and profits in Table~\ref{tab:arms} therefore do not transfer directly to real operations. Future work will repeat the comparison on real orders in field settings and re-examine demand forecasting in real settings.

The two plants are solved separately; this study covers only single-plant decoupling. Future work will place both plants in one coupled model and test whether preference records and regulatory validation remain effective under multi-plant coordination.

The system has run in one enterprise, with five grades and a fourteen-day horizon. The regulatory tests use a limited sample. Future work will extend the setting, examine the preference term on its own, and release a public set of reviewable test examples.

\section{Conclusion}
\label{sec:conclusion}

Using two-plant polypropylene scheduling as the setting, this study gives a division of responsibilities: engineers build the scheduling problem in advance and it does not change in operation, while the agent changes only scenario parameters and penalty coefficients; regulatory constraints are judged by a program independent of the LLM, and a new constraint in natural language cannot rewrite them; operating preferences are stored as database records and become penalty terms in the objective that can be revoked individually.

In the compound-disruption scenario, the system re-solves automatically in 23.39 seconds and meets one preference, with on-time fulfillment and cost no worse than the solver-only approach. On the standard order book, the solver reduces transitional material by 26.15\% relative to the manual schedule. Under a real LLM, regulatory validation blocks red-line instructions, cites clauses for regulation questions, and refuses out-of-domain requests. The comparison shows that the gains in hard cost and transitional material come from the optimization model itself, while automatic re-solving and preference handling come from agent orchestration.

In industrial optimization where violations are costly and regulations can be formalized, a language model can take the role of agent orchestration outside the model; future work will test this division in field settings with more enterprises and longer horizons.

\bibliography{refs}

\appendix

\section{Mathematical Formulation of the Scheduling Model}
\label{app:model}

Each plant is solved as a separate mixed-integer linear programming problem over $T=14$ days. The grade set is $\mathcal{G}=\{\mathrm{T30S},\mathrm{HP500N},\mathrm{Y26},\mathrm{RP340R},\mathrm{K8003}\}$, and the forbidden direct changes are $\mathcal{F}=\{(\mathrm{K8003},\mathrm{RP340R}),(\mathrm{RP340R},\mathrm{K8003})\}$. Let $B$ denote the two plants, which are solved separately, $t\in\{1,\dots,T\}$, and $\mathcal{O}$ the order set. For one plant the decision variables are: a binary $y_{g,t}$ for producing grade $g$ on day $t$; a binary $z_{f,g,t}$ for a change $f\to g$ on day $t$, defined only for allowed pairs $(f,g)\in A$; the prime-product quantity $p_{g,t}$ of grade $g$ on day $t$; surplus-pool intake $x_{s,g,t}$ and its shipment binary $w_{s,g,t}$; and the shortfall $U_o$ of order $o$.

The hard constraints come in several groups. Exactly one grade is produced each day: $\sum_g y_{g,t}=1$. A forbidden pair $(f,g)\in\mathcal{F}$ satisfies $y_{f,t-1}+y_{g,t}\le 1$. A change variable is triggered by two adjacent producing days: $z_{f,g,t}\ge y_{f,t-1}+y_{g,t}-1$. Once a grade starts it runs for at least a stated number of days, and the last days of the horizon carry no change. Capacity is decremented by changeover time as in the disaggregated form, production each day must reach the load lower bound times available capacity, and an outage sets available capacity to zero. Road transfers are written in disaggregated linear form. With $M_{s,g,t}=\min(\mathrm{MOQ},Pool_{s,g,t})$ fixed before solving, the shipment obeys $M_{s,g,t} w_{s,g,t}\le x_{s,g,t}\le Pool_{s,g,t} w_{s,g,t}$, together with a transit time and an initial no-transfer period. Because $M_{s,g,t}$ is fixed before solving, the inequality is linear in the decisions $x$ and $w$. Sums over changes run over allowed pairs $(f,g)\in A$ and the relevant days. Inventory is updated by daily conservation, and the gap between terminal inventory and the dynamic safety-stock target enters the objective as a soft term.

The objective is
\[
Z \;=\; C_{\mathrm{short}} + C_{\mathrm{transport}} + C_{\mathrm{change}} + C_{\mathrm{pen}},
\]
where $C_{\mathrm{short}}$ is shortfall gross-margin loss and late-delivery penalty, $C_{\mathrm{transport}}$ road freight, $C_{\mathrm{change}}$ transitional-material discount and fixed changeover cost, and $C_{\mathrm{pen}}$ contains inventory holding, safety-stock gap, quota deviation, and preference penalties. The preference penalty is part of $C_{\mathrm{pen}}$: for a plant and day designated to avoid a change, a change adds $\Pi_{\mathrm{avoid}}\sum_{t\in avoidSwitchDays}\sum_{(f,g)\in A} z_{f,g,t}$, where $\Pi_{\mathrm{avoid}}$ is a penalty coefficient configured by the enterprise. Soft terms enter only the objective and remove no feasible schedule. Profit equals a decision-independent constant minus $Z$; removing that constant before solving places the optimality gap on the optimizable part. Objective weights are set by hand, and different strategy settings change only their relative weights.

The two plants are not solved together (single-plant decoupling): a decision at one plant does not enter the other plant's constraints, and both use an external surplus fixed before solving, as defined in Section~\ref{sec:method-model}.

\section{Solver against the Human Schedule}
\label{app:kpi}

\begin{table}[h]
\centering
\caption{Solver and manual schedule on the standard order book.}
\label{tab:kpi}
\footnotesize
\begin{tabular}{lrrr}
\toprule
Indicator (fourteen days) & Human schedule & Solver & Change \\
\midrule
On-time fulfillment       & 93.36\% & 100.00\% & $+6.64$ pts \\
Grade transitions         & 6 & 5 & $-1$ \\
Transitional material (t) & 1{,}267.5 & 936.0 & $-26.15\%$ \\
Average inventory (t)     & 13{,}128.7 & 11{,}994.1 & $-8.64\%$ \\
Hard cost (million RMB)   & 3.432 & 2.262 & $-1.170$ \\
Processing time           & 2--4 h & 11.8 s & n/a \\
\bottomrule
\end{tabular}

\vspace{1mm}
{\scriptsize The 100\% figure is a computed upper bound under known orders and fixed inventory, not an execution statistic. This table and Table~\ref{tab:arms} use different orders. The requested optimality gap is 2\%, and the recorded gap is 1.95\%. The 2--4 hours for the manual schedule is a workflow estimate, and the 11.8 seconds for the solver is one solve; the two are on different bases.}
\end{table}

\end{document}